\documentclass[twoside]{article}

\usepackage[preprint]{aistats2026}

\usepackage[utf8]{inputenc}
\usepackage[T1]{fontenc}
\usepackage[round]{natbib}

\usepackage{amsmath,amssymb,amsfonts,amsthm,mathtools}
\usepackage{bm}
\usepackage{booktabs}
\usepackage{array}
\usepackage{enumitem}
\usepackage{float}
\usepackage{algorithm}
\usepackage[noend]{algpseudocode}
\usepackage{graphicx}
\usepackage{microtype}
\usepackage{url}
\usepackage{xcolor}
\usepackage{hyperref}
\usepackage[nameinlink,capitalise]{cleveref}

\hypersetup{
  colorlinks=true,
  linkcolor=blue!55!black,
  citecolor=blue!55!black,
  urlcolor=blue!55!black
}

\theoremstyle{plain}
\newtheorem{theorem}{Theorem}
\newtheorem{proposition}{Proposition}
\newtheorem{corollary}{Corollary}
\newtheorem{lemma}{Lemma}
\newtheorem{assumption}{Assumption}
\theoremstyle{definition}
\newtheorem{definition}{Definition}

\theoremstyle{remark}
\newtheorem{remark}{Remark}

\crefname{theorem}{theorem}{theorems}
\Crefname{theorem}{Theorem}{Theorems}
\crefname{proposition}{proposition}{propositions}
\Crefname{proposition}{Proposition}{Propositions}
\crefname{corollary}{corollary}{corollaries}
\Crefname{corollary}{Corollary}{Corollaries}
\crefname{lemma}{lemma}{lemmas}
\Crefname{lemma}{Lemma}{Lemmas}
\crefname{assumption}{assumption}{assumptions}
\Crefname{assumption}{Assumption}{Assumptions}
\crefname{definition}{definition}{definitions}
\Crefname{definition}{Definition}{Definitions}
\crefname{example}{example}{examples}
\Crefname{example}{Example}{Examples}
\crefname{remark}{remark}{remarks}
\Crefname{remark}{Remark}{Remarks}
\crefname{appendix}{appendix}{appendices}
\Crefname{appendix}{Appendix}{Appendices}

\newcommand{\R}{\mathbb{R}}
\newcommand{\E}{\mathbb{E}}
\newcommand{\Pp}{\mathbb{P}}

\newcommand{\KL}{\operatorname{KL}}
\newcommand{\Cov}{\operatorname{Cov}}
\newcommand{\Var}{\operatorname{Var}}
\newcommand{\tr}{\operatorname{tr}}

\newcommand{\dd}{\,\mathrm{d}}
\newcommand{\eps}{\varepsilon}
\newcommand{\Id}{\mathrm{Id}}
\newcommand{\opdiv}{\operatorname{div}}
\newcommand{\stl}{\mathrm{STL}}
\newcommand{\rp}{\mathrm{RP}}
\newcommand{\rep}{\mathrm{REP}}
\newcommand{\dreg}{\mathrm{DReG}}
\newcommand{\price}{\mathrm{Price}}

\begin{document}

%
\runningtitle{Same Drift, Different Noise}

%
\runningauthor{De, Thielmann, S\"afken}

\twocolumn[

\aistatstitle{Finite-Sample Correspondences between Variational Gradient Estimators and Interacting Particle Flows}

\aistatsauthor{Ananyapam De \And Anton Frederik Thielmann \And Benjamin S\"afken}

\aistatsaddress{Institute for Mathematics \\ TU Clausthal \And
Amazon Music $^{\ast}$ \And
Institute for Mathematics \\ TU Clausthal} ]

\begingroup
\renewcommand\thefootnote{$\ast$}%
\footnotetext{Work done while at Technical University Clausthal.}%
\endgroup

\begin{abstract}
Black-box variational inference (BBVI) and Stein variational gradient descent (SVGD) share the same population kernel flow when SVGD uses the tangent kernel of a reparameterized family. We show that the choice of unbiased gradient estimator determines which empirical flow is realized: the sticking-the-landing (STL) estimator induces score-form SVGD, while full reparameterization (RP) induces divergence-form matrix SVGD. More broadly, every unbiased estimator introduces a finite-rank noise kernel distinct from the drift kernel. We extend this correspondence to importance-weighted autoencoders (IWAE), showing that normalized reparameterized (REP) and doubly reparameterized (DReG) gradients yield interacting particle systems with identical drifts but distinct covariance scalings. Finally, we analyze finite-step effects, bound self-interaction biases, establish a stopped local constant-step contraction for DReG, and derive the REP parameter floor in an additive-noise linear approximation.
\end{abstract}

\section{Introduction}

Stein variational gradient descent (SVGD) \citep{liu2016_stein_variational_gradient_descent} transports an interacting particle system along a kernelized velocity field that minimizes the Kullback--Leibler divergence to a target. It admits an elegant interpretation as a gradient flow in a kernel-induced geometry on the space of probability measures \citep{liu2017_stein_variational_gradient_descent_gradient_flow, duncan2023_geometry_stein_variational_gradient_descent}. Conversely, black-box variational inference (BBVI) \citep{ranganath2014_black_box_variational_inference, pmlr-v32-titsias14} addresses the same problem via stochastic optimization over a parametric family, typically mediated by a differentiable reparameterization \citep{kingma2013auto, rezende2014stochastic}. A striking bridge between these paradigms was established by \citet{chu2020equivalence}: the population BBVI flow exactly coincides with SVGD driven by the tangent kernel of the variational reparameterization map.

However, this equivalence happens under expectations. In practice, stochastic BBVI evaluates finite Monte Carlo batches, while empirical SVGD replaces the population Stein identity with a finite particle average. Crucially, BBVI is not a singular algorithm, but a collection of optimization schemes indexed by the choice of unbiased gradient estimator. For instance, the sticking-the-landing (STL) estimator \citep{roeder2017sticking} and the full reparameterization (RP) estimator share the same expectation, yet they are entirely different random variables. The population equivalence does not determine which
finite-sample SVGD update corresponds to a particular
gradient estimator.

\begin{figure}[t]
\centering
\includegraphics[width=0.28\textwidth]{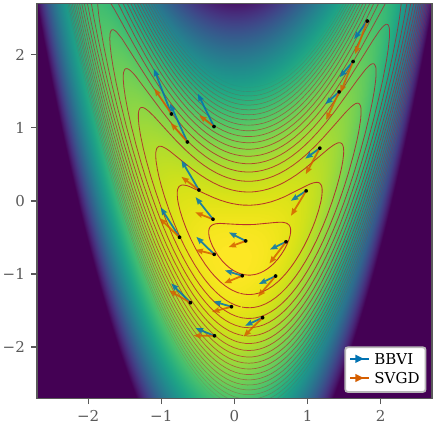}
\caption{Finite-batch fields on the 2D banana target $\log\pi(x_1,x_2)=-\frac12\{x_1^2+[x_2-0.8(x_1^2-1)]^2\}$: for a shared update batch and $20$ evaluation points drawn from $q_\theta$ (red contours), the STL score-form tangent-kernel field (``BBVI'', blue) and the RP divergence-form empirical tangent-kernel SVGD field (``SVGD'', orange) differ despite equal population drift.}
\label{fig:main-mechanism}
\end{figure}

We precisely resolve this ambiguity (Figure~\ref{fig:main-mechanism}). At any fixed variational state, we show that STL induces the \emph{score-form} empirical tangent-kernel flow, which evaluates the variational score explicitly. In contrast, full reparameterization induces the familiar \emph{divergence-form} empirical matrix-SVGD update, where the score is implicitly replaced by a kernel-divergence term. While Stein's identity guarantees these forms are equal in expectation, their empirical finite-sample pathwise trajectories diverge. Specifically, their difference is the tangent-map image of the empirical variational parameter score. The covariance of this difference is the variational Fisher information matrix transported into sample space. Under exact specification, the STL velocity field vanishes pathwise for every sample, whereas the empirical divergence-form SVGD field continues to fluctuate with this transported Fisher covariance. Sticking the landing is thus revealed to be a fundamental particle-space phenomenon.

This exposes a two-kernel principle: the family determines a tangent kernel for drift, while the estimator determines a distinct noise kernel for finite-sample fluctuations. We extend this structural correspondence to multi-sample objectives. For the importance-weighted autoencoder (IWAE) bound \citep{burda2016iwae}, the standard normalized reparameterized gradient (REP) and the doubly reparameterized gradient (DReG) \citep{tucker2019dreg} are both unbiased for the same objective gradient. Yet, they realize fundamentally different \emph{globally interacting} particle systems, coupled by normalized weights. At exact specification, DReG mirrors STL and vanishes pathwise, whereas REP retains particle fluctuations with covariance equal to the transported variational Fisher information scaled by $K^{-1}$. Away from the target, the known $K^{-1}$ and $K^{-3}$ parameter covariance scales of REP and DReG \citep{rainforth2018tighter, tucker2019dreg, finke2019importance, daudel2024learning} are shown to sharpen into joint Gaussian limits for the velocity fields across arbitrary evaluation points. A second-moment identity explains why the two estimators share this
drift. REP obtains it from self-normalization bias, DReG obtains it directly, and both reduce the $\chi^2$ divergence at rate $K^{-1}$ \citep{finke2019importance}.

\paragraph{Summary of Contributions.}
Beyond resolving a formal equivalence, this finite-sample correspondence yields three concrete payoffs—explaining why estimators converge or stall, predicting cross-particle uncertainty, and delineating when BBVI and SVGD guarantees transfer:
\begin{enumerate}
    \item \textbf{Finite-sample correspondence and Fisher noise.}
    We identify STL and RP with score- and divergence-form
    tangent-kernel flows, factor their discrepancy through
    Fisher information, and separate drift geometry ($K_\theta$) from
    estimator-dependent noise kernels ($\mathcal C_\theta^e$).

    \item \textbf{Importance-weighted flows and convergence floors.}
    We derive REP/DReG particle fields and joint Gaussian
    limits, characterize their shared leading drift, and
    show how $O(K^{-1})$ IWAE curvature collapse causes REP's $\eta/2$ floor while DReG contracts linearly.

    \item \textbf{Discrete-time transfer and predictive variance.}
    We prove an exact affine parameter--particle identity, clarify when BBVI guarantees transfer to SVGD, and show that $\mathcal C_\theta^e$ accurately predicts downstream predictive variance where an independence assumption fails eightfold.
\end{enumerate}

\paragraph{Relation to prior work.} Our work intersects with three main areas of existing research. First, matrix-valued SVGD kernels were originally introduced by \citet{wang2019matrixsvgd}. The tangent kernel $K_\theta$ we introduce belongs to this kind of matrix kernel but instead of choosing the kernel freely, it is determined by a variational family (see also \citet{feng2017learning} for amortized SVGD projections onto parametric maps). Second, while standard finite-particle and non-asymptotic analyses of SVGD \citep{korba2020svgd,shi2024finite} examine how an empirical flow converges to its population counterpart under a fixed kernel, our focus is entirely different. We ask a more fundamental question:
\begin{quote}
\emph{What empirical flow does a specific estimator actually produce on a parametric family, and what is the underlying noise law across particles?}
\end{quote}
Finally, a growing body of work looks at the variance and convergence of reparameterized BBVI in parameter space \citep{domke2019variance,domke2020smoothness,domke2023convergence,kim2023convergence,kim2024linear}. When analyzing the long-term, finite-step behavior of these algorithms, we rely on established stochastic approximation theory \citep{mandt2017sgd,dieuleveut2020sgd,kim2024linear}, and we adopt Price-type Gaussian gradients from \citet{kim2026price}.

\section{From parameter motion to a tangent-kernel flow}\label{sec:setup}

Let $\theta\in\Theta\subseteq\R^p$, let $\eps\sim\omega$, and write $X=f_\theta(\eps)\in\R^d$ for a differentiable reparameterization of the variational law $q_\theta=(f_\theta)_\#\omega$. We minimize $F(\theta)=\KL(q_\theta\Vert\pi)$ for a positive target density $\pi$.

\begin{assumption}\label{ass:regularity}
The map $(\theta,\eps)\mapsto f_\theta(\eps)$ is jointly twice continuously differentiable (in particular, with continuous mixed partial derivatives $\partial_{\theta_j}\nabla_\eps f_\theta(\eps)$) and is a diffeomorphism in $\eps$ for every $\theta$. The densities $q_\theta$ and $\pi$ are positive and continuously differentiable. Differentiation may be interchanged with expectation, all displayed second moments are finite, and the vector fields below satisfy the boundary conditions needed for integration by parts.
\end{assumption}

The diffeomorphism assumption lets us label a sample-space point $x$ by its unique latent preimage. The Eulerian tangent map and tangent kernel are $U_\theta(x):=D_\theta f_\theta(f_\theta^{-1}(x))\in\R^{d\times p}$ and $K_\theta(x,x'):=U_\theta(x)U_\theta(x')^\top\in\R^{d\times d}$. If a symmetric positive-definite parameter preconditioner $P_\theta$ is used, the corresponding kernel is $K_\theta^P(x,x'):=U_\theta(x)P_\theta U_\theta(x')^\top$, we use $P_\theta=I$ unless stated otherwise. The $j$th column $u_{\theta,j}$ of $U_\theta$ is the sample-space velocity generated by perturbing $\theta_j$. The kernel $K_\theta$ records how a parameter update couples two generated samples and is a matrix-valued kernel in the sense of \citet{wang2019matrixsvgd}. Two scores appear throughout and should not be confused, the spatial score residual is $r_\theta(x)=\nabla_x\log q_\theta(x)-\nabla_x\log\pi(x)$ and the parameter score at fixed $x$ is $s_\theta(x)=\nabla_\theta\log q_\theta(x)$. The variational Fisher information is $\mathcal I_\theta=\E_{q_\theta}[s_\theta s_\theta^\top]$.

Subscripts indicate the batch size or number of importance
samples, and superscripts identify the estimator. For example,
$\widehat v_B^{\stl}$ uses $B$ samples for STL, while
$\widehat v_K^{\rep}$ and $G_K^{\rep}$ use $K$ importance
samples for REP.

The continuity equation relates changes in the variational
parameters to the resulting transport of probability mass
\citep{ambrosio2008gradientflows,villani2009optimal}.
The following lemma gives the form needed here.

\begin{lemma}\label{lem:transport}
Under Assumption~\ref{ass:regularity}, each tangent field
$u_{\theta,j}$ satisfies the continuity equation
\[
\partial_{\theta_j}q_\theta
+\nabla\!\cdot(q_\theta u_{\theta,j})=0,
\qquad j=1,\ldots,p,
\]
in the weak sense. Equivalently, the parameter score satisfies
\begin{equation}\label{eq:transport}
s_\theta(x)
=
-\opdiv U_\theta(x)^\top
-U_\theta(x)^\top\nabla_x\log q_\theta(x),
\end{equation}
where
$[\opdiv U_\theta(x)^\top]_j
=\nabla_x\!\cdot u_{\theta,j}(x)$.
\end{lemma}

The identity in \eqref{eq:transport} shows that the parameter score decomposes into the local expansion of the reparameterization map, $\nabla\cdot u_{\theta,j}$, and its directional motion along the spatial score of $q_\theta$. A key consequence of this structure is that the Fisher information matrix $\mathcal I_\theta$ can be expressed as a Gram matrix of weighted divergences of these tangent fields. This geometric link is precisely what transforms the finite-sample residual analyzed in Section~\ref{sec:fisher} from a standard mean-zero remainder into an exact pathwise covariance formula.

\section{Two unbiased estimators induce two empirical flows}\label{sec:correspondence}

The reparameterized KL integrand is $\ell_\theta(\eps)=\log q_\theta(f_\theta(\eps))-\log\pi(f_\theta(\eps))$. Differentiating the entire integrand gives the full reparameterization contribution. STL removes the parameter-score term. At a sample $x\sim q_\theta$,
\begin{equation*}
\begin{aligned}
h^{\stl}(x)&=U_\theta(x)^\top r_\theta(x),\\
h^{\rp}(x)&=h^{\stl}(x)+s_\theta(x).
\end{aligned}
\end{equation*}
Because $\E_{q_\theta}s_\theta(X)=0$, both are unbiased for $\nabla F(\theta)$. Lemma~\ref{lem:transport} also gives $h^{\rp}(x)=-\opdiv U_\theta(x)^\top-U_\theta(x)^\top\nabla\log\pi(x)$.

Consider i.i.d.\ update samples $z_1,\ldots,z_B\sim q_\theta$ and the stochastic parameter step $\theta_B^+=\theta-\eta\overline h_B^e$ with $\overline h_B^e=B^{-1}\sum_{b=1}^B h^e(z_b)$. To first order in $\eta$, this step moves an evaluation point $x$ with velocity $\widehat v_B^e(x)=-U_\theta(x)\overline h_B^e$.

\begin{theorem}\label{thm:correspondence}
Under Assumption~\ref{ass:regularity},
\begin{equation*}
\widehat v_B^{\stl}(x)=\frac1B\sum_{b=1}^B K_\theta(x,z_b)\bigl\{\nabla\log\pi(z_b)-\nabla\log q_\theta(z_b)\bigr\},
\end{equation*}
\begin{equation*}
\widehat v_B^{\rp}(x)=\frac1B\sum_{b=1}^B\Bigl\{K_\theta(x,z_b)\nabla\log\pi(z_b)+\nabla_{z_b}\!\cdot K_\theta(x,z_b)\Bigr\}.
\end{equation*}
Here $\nabla_{z}\!\cdot K_\theta(x,z)$ denotes the row-wise matrix divergence $[\nabla_{z}\!\cdot K_\theta(x,z)]_k:=\sum_{l=1}^d \partial_{z_l}[K_\theta(x,z)]_{kl}=[U_\theta(x)\opdiv U_\theta(z)^\top]_k$.
Thus STL is exactly the score-form empirical tangent-kernel flow, while full reparameterization is exactly the usual divergence-form empirical matrix-SVGD velocity for the same kernel.
\end{theorem}

The STL field uses the variational
score explicitly, while the RP field uses the kernel divergence. Stein's identity makes their
expectations equal but their finite-batch values 
differ. Theorem~\ref{thm:correspondence} describes particle motion
to first order in the step size. In BBVI, a parameter update
moves all particles through the same map $f_\theta$.
Updating the particles directly by an Euler step agrees
with this motion to first order, but for nonlinear
$f_\theta$ the two updates can differ by $O(\eta^2)$
(see Section~\ref{sec:discrete}). The directly updated
particles need not correspond to any shared parameter
value. For affine families, the updates agree exactly
at every iteration (Proposition~\ref{prop:affine}).

\section{The empirical Stein residual is Fisher noise}\label{sec:fisher}

Theorem~\ref{thm:correspondence} shows that STL and RP realize different empirical particle velocities despite sharing the same expectation. We now isolate their exact pathwise difference and show that it is not generic Monte Carlo noise, but the transported variational parameter score.

Define $R_B(x):=\widehat v_B^{\rp}(x)-\widehat v_B^{\stl}(x)$.

\begin{theorem}\label{thm:fisher}
For every $x\in\mathbb R^d$,
\begin{equation*}
R_B(x)=-U_\theta(x)\overline s_B,\qquad \overline s_B:=B^{-1}\sum_{b=1}^B s_\theta(z_b),
\end{equation*}
and equivalently $R_B$ is the empirical Stein residual
\begin{equation*}
R_B(x)=\frac1B\sum_{b=1}^B\Bigl\{\nabla_{z_b}\!\cdot K_\theta(x,z_b)+K_\theta(x,z_b)\nabla\log q_\theta(z_b)\Bigr\}.
\end{equation*}
For fixed evaluation points $x,x'\in\mathbb R^d$, independent of the update samples, $\E R_B(x)=0$ and
\begin{equation}\label{eq:fisher-cov}
\Cov\bigl(R_B(x),R_B(x')\bigr)=\frac1B\,U_\theta(x)\mathcal I_\theta U_\theta(x')^\top.
\end{equation}
\end{theorem}

Theorem~\ref{thm:fisher} identifies the empirical Stein residual
as the parameter-score average mapped into sample space by
$-U_\theta(x)$. Its covariance is therefore determined
by the variational Fisher information. In particular, for
each fixed $x$,
\[
\E\|R_B(x)\|^2
=\frac{1}{B}\tr\!\left(
U_\theta(x)\mathcal I_\theta U_\theta(x)^\top
\right).
\]

\begin{remark}
Theorem~\ref{thm:fisher} takes the evaluation point independently of the update samples. In empirical SVGD an evaluation point is typically one of the update samples used to estimate the field. The diagonal term then creates a conditional bias of order $B^{-1}$, and a leave-one-out field removes it at the same leading covariance (Appendix~\ref{app:self-interaction}).
\end{remark}

\begin{corollary}\label{cor:landing}
Suppose $q_{\theta_*}=\pi$. Then $h^{\stl}(\cdot\,;\theta_*)=0$ and $\widehat v_B^{\stl}(\cdot\,;\theta_*)=0$ for every sample and every batch, whereas
\begin{equation*}
\widehat v_B^{\rp}(x;\theta_*)=-U_{\theta_*}(x)\overline s_{B,*}
\end{equation*}
with covariance \eqref{eq:fisher-cov} at $\theta_*$. The population tangent-kernel SVGD flow is stationary at the target, but its divergence-form empirical realization generally continues to fluctuate.
\end{corollary}

STL exploits the exact pathwise cancellation between target and variational spatial scores \citep{roeder2017sticking}. Interestingly, our correspondence shows how this cancellation appears in particle space. The score-form tangent-kernel field vanishes for every update batch, whereas the divergence-form field generally retains fluctuations with covariance given by the transported variational Fisher information. This is, to our knowledge, the first particle-space characterization of the STL mechanism.

\section{Every estimator induces a noise kernel}\label{sec:noise-kernel}

The Fisher residual of Theorem~\ref{thm:fisher} is one instance of a general principle: every unbiased gradient estimator preserves the same tangent-kernel drift $K_\theta$ while inducing its own finite-rank noise kernel across particles. Let $h^e(\theta,\xi)\in\R^p$ be any unbiased estimator of $g(\theta)=\nabla F(\theta)$ with covariance $\Sigma^e(\theta)$, and let $\widehat v_B^e(x)=-U_\theta(x)\overline h_B^e$ be the induced random velocity. Its mean is the common drift $v(x)=-U_\theta(x)g(\theta)$.

\begin{definition}\label{def:noise-kernel}
The noise kernel of estimator $e$ is
\begin{equation*}
\begin{aligned}
&\mathcal C_\theta^e(x,x')
:=U_\theta(x)\Sigma^e(\theta)U_\theta(x')^\top,\\
&\Cov(\widehat v_B^e(x),\widehat v_B^e(x'))
=\tfrac1B\,\mathcal C_\theta^e(x,x').
\end{aligned}
\end{equation*}
\end{definition}

\begin{proposition}\label{prop:noise-kernel}
$\mathcal C_\theta^e$ is a positive-semidefinite matrix-valued kernel. On any finite set of evaluation points its Gram matrix has rank at most $\operatorname{rank}(\Sigma^e)\le p$ and for any fixed collection of evaluation points, $\sqrt B(\widehat v_B^e-v)$ converges in distribution to a centered Gaussian field with covariance kernel $\mathcal C_\theta^e$.
\end{proposition}

The tangent kernel $K_\theta$ determines how the variational family translates the population gradient into particle motion. The noise kernel $\mathcal C_\theta^e$ describes how the chosen estimator correlates fluctuations across particles. Thus, estimators with the same expected gradient induce the same drift but can produce different particle fluctuations.

\begin{remark}
Since $h^{\rp}=h^{\stl}+s_\theta$, $\Sigma^{\rp}=\Sigma^{\stl}+\mathcal I_\theta+C_\theta+C_\theta^\top$ with $C_\theta=\E[(h^{\stl}-g)s_\theta^\top]$ of either sign, so neither estimator dominates globally. Exact specification is special because $\Sigma^{\stl}=0$ and $\Sigma^{\rp}=\mathcal I_\theta$. Appendix~\ref{app:gaussian-details} maps the exact ordering and Loewner-incomparability regions in a Gaussian family.
\end{remark}

\begin{remark}
At a perfectly specified optimum with invertible Fisher information and natural-gradient preconditioning $P_\theta=\mathcal I_\theta^{-1}$, the full-RP particle noise kernel becomes $U_{\theta_*}(x)P_{\theta_*}\mathcal I_{\theta_*}P_{\theta_*}^\top U_{\theta_*}(x')^\top=K_{\theta_*}^{\mathcal I_{\theta_*}^{-1}}(x,x')$, meaning the drift and noise kernels coincide. Thus, at exact specification, the covariance of RP-induced
particle fluctuations is governed by the same kernel as the population flow.
\end{remark}

\section{Importance-weighted interacting flows}\label{sec:iwae}

We now test whether this two-kernel separation extends beyond i.i.d.\ ELBO batches to globally coupled importance-weighted particles—and find that DReG and REP replay the exact STL/RP dichotomy with a striking $K$-scaling twist. Normalized importance weights turn independent samples into an interacting system, and the estimator choice again selects the empirical flow. For an unnormalized target $\widetilde\pi$, the $K$-particle IWAE objective $$\mathcal L_K(\theta)=\E\Bigg[\log\bigg(\frac{1}{K}\sum_{i=1}^K w_i\bigg)\Bigg]$$ with $w_i=w_\theta(z_i)=\widetilde\pi(z_i)/q_\theta(z_i)$ and $z_i=f_\theta(\eps_i)$ \citep{burda2016iwae}. With normalized weights $\bar w_i=w_i/\sum_j w_j$ and components
\begin{equation*}
a_\theta(z)=U_\theta(z)^\top\nabla_z\log w_\theta(z),
\qquad
s_\theta(z)=\nabla_\theta\log q_\theta(z),
\end{equation*}
the standard reparameterized (REP) and doubly reparameterized (DReG) \citep{tucker2019dreg} estimators, with $a_i:=a_\theta(z_i)$ and $s_i:=s_\theta(z_i)$, are
\begin{align*}
G_K^{\rep}=\sum_{i=1}^K\bar w_i\,(a_i-s_i),
\qquad
G_K^{\dreg}&=\sum_{i=1}^K\bar w_i^2\,a_i,
\\
\E[G_K^{\rep}]=\E[G_K^{\dreg}]&=\nabla_\theta\mathcal L_K(\theta).
\end{align*}
The last equality holds exactly at every finite $K$ \citep{tucker2019dreg}. Since $\mathcal L_K$ is maximized, the induced velocity for estimator $e\in\{\rep,\dreg\}$ is the ascent field $\widehat v_K^e(x)=U_\theta(x)G_K^e$.

\begin{theorem}\label{thm:iw-correspondence}
Under Assumption~\ref{ass:regularity},
\begin{align*}
\widehat v_K^{\rep}(x)&=\sum_{i=1}^K\bar w_i\Bigl\{K_\theta(x,z_i)\nabla_{z_i}\log\widetilde\pi(z_i)+\nabla_{z_i}\!\cdot K_\theta(x,z_i)\Bigr\},
\\
\widehat v_K^{\dreg}(x)&=\sum_{i=1}^K\bar w_i^2\,K_\theta(x,z_i)\nabla_{z_i}\log w_\theta(z_i).
\end{align*}
\end{theorem}
Both are globally interacting particle systems and every normalized weight couples all $K$ sample locations. REP is a self-normalized divergence-form flow toward $\widetilde\pi$. DReG is a squared-weight score-residual flow.

\begin{corollary}\label{cor:iw-target}
If $q_{\theta_*}\propto\widetilde\pi$, then $\nabla\log w_{\theta_*}=0$, hence $G_K^{\dreg}=0$ and $\widehat v_K^{\dreg}\equiv0$ pathwise, while $G_K^{\rep}=-K^{-1}\sum_i s_{\theta_*}(z_i)$ and, for evaluation points independent of the update samples,
\begin{equation*}
\Cov\bigl(\widehat v_K^{\rep}(x),\widehat v_K^{\rep}(x')\bigr)=\frac1K\,U_{\theta_*}(x)\mathcal I_{\theta_*}U_{\theta_*}(x')^\top.
\end{equation*}
\end{corollary}
DReG and REP are therefore the exact multi-particle extensions of the STL/RP pair, with $K$ playing the role of $B$.

To make these target-point noise kernels concrete, Appendix~\ref{app:gaussian-details} (Table~\ref{tab:gaussian-target}) computes them in closed form for a Gaussian location--scale family, including the Price estimator \citep{kim2026price} alongside STL, RP, DReG, and REP. At the exact optimum, STL and DReG vanish, Price retains only translation noise, and REP reproduces full RP attenuated by $K^{-1}$ (summarized in Table~\ref{tab:correspondence-summary}). Because this family is affine, Proposition~\ref{prop:affine} implies that the RP--STL discrepancy is purely the Fisher residual of Theorem~\ref{thm:fisher}, with no nonlinear curvature term.

\begin{table*}[t]
\centering
\caption{Summary of finite-sample correspondences across ELBO ($B$ batch samples) and IWAE ($K$ importance particles). Estimators in each pair share the same population drift governed by $K_\theta$, but induce distinct empirical particle flows, target-point noise kernels, and finite-step behaviors.}
\label{tab:correspondence-summary}
\footnotesize
\setlength{\tabcolsep}{3.5pt}
\begin{tabular}{@{}llllll@{}}
\toprule
Est. & Obj. & Empirical particle flow & Target noise ($q_{\theta_*}=\pi$) & Off-target & Constant-step \\
\midrule
STL & ELBO & Score ($K_\theta r_\theta$) & $0$ (pathwise) & $B^{-1/2}$ & Linear contraction \\
RP & ELBO & Div.\ ($K_\theta\nabla\log\pi+\nabla\cdot K_\theta$) & $B^{-1}U_{\theta_*}\mathcal I_{\theta_*}U_{\theta_*}^\top$ & $B^{-1/2}$ & $\frac{\eta}{B(2-\eta\lambda)}$ floor \\[2pt]
DReG & IWAE & $\bar w_i^2 K_\theta\nabla\log w_\theta$ & $0$ (pathwise) & $K^{-3/2}$ & Local contraction \\
REP & IWAE & $\bar w_i[K_\theta\nabla\log\widetilde\pi+\nabla\cdot K_\theta]$ & $K^{-1}U_{\theta_*}\mathcal I_{\theta_*}U_{\theta_*}^\top$ & $K^{-1/2}$ & $\frac{\eta}{2-\eta\lambda/K}$ floor \\
\bottomrule
\end{tabular}
\end{table*}

\subsection{Two fluctuation scales as velocity-field limits}\label{sec:clt}

Away from the target, the REP and DReG parameter gradients fluctuate at scales $K^{-1/2}$ and $K^{-3/2}$, respectively \citep{rainforth2018tighter,tucker2019dreg,daudel2024learning}. We lift these parameter-space scalings to joint Gaussian limits for the induced velocity fields across arbitrary evaluation points, and derive a second-moment identity showing that both estimators share the same $O(K^{-1})$ $\chi^2$-reducing leading drift.

Define $W=w_\theta(Z)$, $H=W(a_\theta(Z)-s_\theta(Z))$, $A=W^2a_\theta(Z)$ for $Z\sim q_\theta$, with $\mu=\E W=\int\widetilde\pi>0$ and $\mu_A=\E A$. Sample averages give the exact ratio forms
\begin{equation*}
G_K^{\rep}=\overline H_K/\overline W_K,
\qquad
G_K^{\dreg}=K^{-1}\,\overline A_K/(\overline W_K)^2.
\end{equation*}

\begin{lemma}\label{lem:iw-second-moment}
Whenever differentiation of the second importance-weight moment is justified,
\begin{equation*}
\begin{aligned}
\E[H]=0,
\qquad
\E[W^2s_\theta(Z)]&=2\E[W^2a_\theta(Z)]=2\mu_A,\\
\Cov(H,W)=-\mu_A.
\end{aligned}
\end{equation*}
\end{lemma}

\begin{assumption}\label{ass:clt}
$W,H,A$ have finite $2+\delta$ moments for some $\delta>0$, $W>0$ a.s., $\mu>0$, and the families $\{K\|G_K^{\rep}-g_K\|^2\}_{K\ge1}$, $\{K^3\|G_K^{\dreg}-g_K\|^2\}_{K\ge1}$, and $\{K R_{2,K}^2\}_{K\ge1}$ are uniformly integrable (where $R_{2,K}$ is the second-order Taylor remainder of $f(\overline A_K,\overline W_K)$). Since $A=W^2a_\theta(Z)$, the DReG condition requires $\E[W^{4+2\delta}\|a_\theta(Z)\|^{2+\delta}]<\infty$. Unless $a_\theta$ attenuates weight tails, this is a finite fourth-plus moment of $W$, substantially stronger than the $\chi^2$-type condition $\E[W^2]<\infty$. Severe weight degeneracy is therefore excluded.
\end{assumption}

\begin{theorem}\label{thm:operator-clt}
Let $g_K=\nabla_\theta\mathcal L_K(\theta)$ be the exact common drift. Under Assumptions~\ref{ass:regularity} and~\ref{ass:clt} and the differentiation-under-expectation condition of Lemma~\ref{lem:iw-second-moment},
\begin{equation*}
\begin{aligned}
\sqrt K\,(G_K^{\rep}-g_K)
&\Rightarrow\mathcal N(0,\Sigma_\infty^{\rep}),\\
K^{3/2}(G_K^{\dreg}-g_K)
&\Rightarrow\mathcal N(0,\Sigma_\infty^{\dreg}),
\end{aligned}
\end{equation*}
with $\Sigma_\infty^{\rep}=\mu^{-2}\E[HH^\top]$ and
$\Sigma_\infty^{\dreg}=\Cov\bigl((A-\mu_A)/\mu^2-2\mu_A(W-\mu)/\mu^3\bigr)$.
Moreover, for any finite set of evaluation points fixed independently of the update samples, the scaled velocity fields converge jointly to centered Gaussian fields with block covariance kernels
\begin{equation*}
\mathcal C_\infty^e(x,x')=U_\theta(x)\Sigma_\infty^eU_\theta(x')^\top
\end{equation*}
where $e\in\{\rep,\dreg\}$ and the common drift satisfies
$g_K=\mu_A/(K\mu^2)+O(K^{-2})$.
\end{theorem}
Thus DReG removes the dominant $O(K^{-1/2})$ fluctuation. Writing $\pi:=\widetilde\pi/\mu$ for the normalized target, this also has a simple interpretation in terms of importance-weight variability \[
g_K
=-\frac{1}{2K}\nabla_\theta\chi^2(\pi\Vert q_\theta)
+O(K^{-2}).
\]
Thus, both estimators move the
variational parameters toward reducing the relative variance
of the importance weights. The STL/RP and DReG/REP pairs are thus parallel at every order we
examine: in the empirical flow (score vs.\ divergence form), at the
target (pathwise zero vs.\ Fisher noise), and in the fluctuation
scale away from the target ($K^{-3/2}$ vs.\ $K^{-1/2}$).

\subsection{A convergence separation at exact specification}\label{sec:dreg-convergence}

Corollary~\ref{cor:iw-target} is not only a statement about one update but says that DReG noise is \emph{multiplicative}, it vanishes with the distance to an exactly specified optimum while REP noise is \emph{additive} there. Multiplicative noise is precisely the mechanism behind the linear convergence of constant-step STL under exact specification \citep{kim2024linear}, an instance of the strong-growth condition of \citet{vaswani2019fast}. We verify the mechanism for DReG and record the resulting separation. Since $\mathcal L_K(\theta)\le\log\mu$ with equality iff $w_\theta$ is a.s.\ constant, an exactly specified $\theta_*$ is a global maximizer of $\mathcal L_K$ for every $K$.

\begin{assumption}\label{ass:local}
Let $q_{\theta_*}\propto\widetilde\pi$ with $\theta_*$ interior to $\Theta$. There is a bounded convex neighborhood $N$ of $\theta_*$ on which the following conditions hold. (i) The function $\mathcal L_K$ is twice continuously differentiable and locally strongly concave, in the sense that $(\theta-\theta_*)^\top\nabla\mathcal L_K(\theta)\le-\tfrac m2\|\theta-\theta_*\|^2$ for all $\theta\in N$ and some $m>0$. (ii) For $\omega$-almost every $\eps$, the latent-coordinate field $\tilde a_\theta(\eps):=D_\theta f_\theta(\eps)^\top(\nabla_z\log w_\theta)(f_\theta(\eps))$ is differentiable in $\theta$ on $N$ with $\sup_{\theta\in N}\|\partial_\theta\tilde a_\theta(\eps)\|_{\mathrm{op}}\le M(\eps)$ and $\E_\omega[M(\eps)^2]<\infty$.
\end{assumption}

Because $w_{\theta_*}$ is constant, $\tilde a_{\theta_*}\equiv0$, so (ii) and convexity of $N$ give $\|\tilde a_\theta(\eps)\|\le M(\eps)\|\theta-\theta_*\|$ on $N$: the score-residual components of DReG shrink linearly with the distance to the optimum, path by path.

The REP side of the separation requires one more ingredient. Its noise at $\theta_*$ is additive with covariance $\mathcal I_{\theta_*}/K$, but a naive intuition of the floor being proportional to $\eta/K$ is wrong because the curvature of $\mathcal L_K$ at exact specification collapses at the same rate as well.

\begin{lemma}
\label{lem:iw-curvature}
Let $q_{\theta_*}=\widetilde\pi/\mu$, and suppose that the
latent-expectation representations of the normalized
importance-weight mean and of $\mathcal L_K$ may be
differentiated twice under the expectation. Then, for every
finite $K$,
\begin{equation*}
\nabla_\theta^2\mathcal L_K(\theta_*)
=-\frac{\mathcal I_{\theta_*}}{K}.
\end{equation*}
\end{lemma}

This predicts that increasing $K$ reduces
the gap in the IWAE bound without eliminating parameter
fluctuations, whose stationary variance approaches a value
proportional to $\eta$. This complements the signal-to-noise
analysis of \citet{rainforth2018tighter} by showing how REP
noise can persist in the parameter iterates even as the
bound approaches its optimum.

\begin{proposition}
\label{prop:dreg-linear}
Under Assumptions~\ref{ass:regularity} and~\ref{ass:local},
there exists $c_K\le K\E_\omega[M(\eps)^2]$ such that
\begin{equation*}
\E\|G_K^{\dreg}(\theta)\|^2
\le c_K\|\theta-\theta_*\|^2,
\qquad \theta\in N.
\end{equation*}
Consider
$\theta_{t+1}=\theta_t+\eta G_K^{\dreg}(\theta_t)$,
using fresh independent batches, with deterministic
$\theta_0\in N$. Run the recursion until its first exit
from $N$ and freeze it thereafter.
If $0<\eta<m/c_K$, then
\begin{equation}\label{eq:dreg-linear-rate}
\E\!\left[
\mathbf 1_{\{\tau>t\}}\|\theta_t-\theta_*\|^2
\right]
\le \rho^t\|\theta_0-\theta_*\|^2,
\end{equation}
where $\tau=\inf\{t\ge0:\theta_t\notin N\}$ and
$\rho<1$.
\end{proposition}

The strong-growth bound shows that the expected squared
DReG update vanishes quadratically with the distance to
$\theta_*$.
Equation~\eqref{eq:dreg-linear-rate} bounds the error
weighted by the event that the recursion has not exited
$N$, and Doob's maximal inequality bounds the exit probability $\Pp(\tau<\infty)$ for trajectories initialized sufficiently close to $\theta_*$. Because Lemma~\ref{lem:iw-curvature} gives $m=O(K^{-1})$ in Assumption~\ref{ass:local}(i), achieving a step-size threshold $m/c_K=\Theta(K^{-1})$ (matching the $t\eta/K$ time scaling in Figure~\ref{fig:main-iwae}) relies on the sharper weighted bound $c_K=\sup_{\theta\in N}\E[\sum_{i=1}^K \bar w_i(\theta)M(\eps_i)^2]=O(1)$ noted at the end of Appendix~\ref{app:iw-proofs} rather than the coarse bound $c_K\le K\E_\omega[M(\eps)^2]$. This gives an IWAE counterpart to the constant-step convergence mechanism established for STL in the ELBO setting.

At $\theta_*$, the REP gradient estimator has covariance
$\mathcal I_{\theta_*}/K$, while
$\nabla^2\mathcal L_K(\theta_*)=-\mathcal I_{\theta_*}/K$.
Thus, increasing $K$ reduces both the gradient-noise
covariance and the local restoring drift by the same factor.
For constant-step ascent with fresh independent batches,
the additive-noise linear approximation has stationary
variance
\[
\frac{\eta}{2-\eta\lambda/K}
\]
along a unit Fisher eigenvector with eigenvalue $\lambda>0$,
provided $0<\eta\lambda/K<2$. For fixed $\eta$ and $\lambda$,
this variance approaches $\eta/2$ as $K\to\infty$. The comparison is even more striking at matched speed. Since the restoring
drift scales as $\lambda/K$, keeping the per-step contraction
$1-\eta\lambda/K$ fixed requires $\eta\propto K$, and then the
stationary REP variance $\eta/(2-\eta\lambda/K)$ grows linearly in
$K$. More importance samples make REP's parameter iterates
\emph{noisier} at a fixed convergence rate.

Assumption~\ref{ass:local}(ii) controls the sensitivity of
the latent-coordinate score-residual field through a
square-integrable derivative envelope under the base measure.
This condition differs from the importance-weight moment
conditions in Assumption~\ref{ass:clt}.
The fixed-$K$ strong-growth proof uses
$0\le\bar w_i\le1$ and $\sum_i\bar w_i=1$, and does not
require a finite fourth moment of the unnormalized weights.

\section{Consequences for discrete algorithms}\label{sec:discrete}

All results so far compare first-order velocity fields at a fixed variational state $\theta$. We now examine what survives when algorithms actually step forward with finite step size $\eta>0$, isolating the roles of estimator variance and manifold curvature.

\begin{remark}
For two unbiased estimators of the same gradient, the
covariance difference changes the expected value of a smooth
observable at order $\eta^2/B$. At exact specification, this
gives full RP a nonnegative second-order contribution to $F$,
while the STL update is zero. The Taylor expansion is given
in Appendix~\ref{app:weak-bias}
\citep{mandt2017sgd,dieuleveut2020sgd}.
\end{remark}

Parameter updates can also differ from direct particle
Euler steps. For a fixed latent label,
\begin{equation*}
f_{\theta-\eta\overline h_B^e}(\eps)
=f_\theta(\eps)-\eta U_\theta(x)\overline h_B^e+\frac{\eta^2}{2}D_\theta^2f_\theta(\eps)
[\overline h_B^e,\overline h_B^e]+o(\eta^2).
\end{equation*}
The curvature term vanishes for affine families, giving
an exact correspondence at finite step sizes.

\begin{proposition}\label{prop:affine}
Let $f_\theta(\eps)=m+A\eps$, identifying
$\theta=(m,A)$ with $(m,\operatorname{vec}(A))$ so that $U_\theta(x)\overline h_t^{\rp}=\delta m_t+\delta A_t\eps$, and fix tracked latent labels
$\eps_1,\ldots,\eps_M$. Initialize
$x_i^{(0)}=f_{\theta_0}(\eps_i)$.
At iteration $t$, choose update labels
$\xi_1^{(t)},\ldots,\xi_B^{(t)}$ and set
\[
z_b^{(t)}=f_{\theta_t}(\xi_b^{(t)}),
\qquad
\overline h_t^{\rp}
=\frac1B\sum_{b=1}^B
h^{\rp}(z_b^{(t)};\theta_t).
\]
Consider the coupled updates
\[
\begin{aligned}
\theta_{t+1}
&=\theta_t-\eta_t\overline h_t^{\rp},\\
x_i^{(t+1)}
&=x_i^{(t)}+\eta_t\widehat v_t^{\rp}(x_i^{(t)}),
\end{aligned}
\]
where $\widehat v_t^{\rp}$ is the divergence-form
tangent-kernel field computed from the same update batch.
Then
\(x_i^{(t)}=f_{\theta_t}(\eps_i)\)
for every tracked particle and every iteration for which
the parameter iterates remain in the admissible domain
and $A_t$ remains invertible.
The identity is pathwise and holds for both reused and
fresh update labels.
\end{proposition}

When $M=B$ and $\xi_b^{(t)}=\eps_b$ at every iteration,
the tracked particles themselves supply the update batch.
The resulting parameter recursion optimizes the fixed
empirical objective
\[
\widehat F_B(\theta)
=\frac1B\sum_{b=1}^B
\left\{
\log q_\theta(f_\theta(\eps_b))
-\log\pi(f_\theta(\eps_b))
\right\}.
\]
In contrast, drawing the update labels independently from
$\omega$ at each iteration gives the conditional unbiasedness
required by stochastic BBVI convergence results.
In that scheme, the tracked particles are transported using
a fresh auxiliary update batch, rather than necessarily
supplying the update batch themselves. Proposition~\ref{prop:affine} permits a BBVI guarantee to be
transferred to this coupled construction when the estimator,
parameterization, step sizes, and domain
conditions match those of the original guarantee.
Any transferred statement retains its original convergence
criterion.

\section{Experiments}\label{sec:experiments}

We now test the three practical payoffs of the correspondence: (i) the REP/DReG convergence separation at exact specification, (ii) separating finite-batch estimator noise from finite-step nonlinear curvature, and (iii) using the noise kernel $\mathcal C_\theta^e$ to predict downstream posterior predictive variance. Details are given in Appendix~\ref{app:experiment-details}.

\begin{figure}[h]
\centering
\includegraphics[width=0.8\columnwidth]{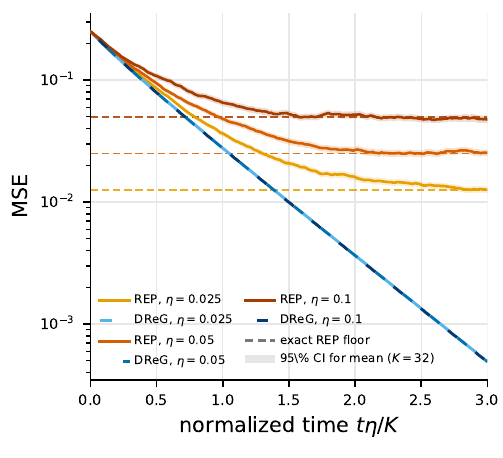}
\caption{Constant-step optimization at exact specification for
$K=32$ and $\eta\in\{0.025,0.05,0.1\}$.
Curves show mean squared error over $2{,}000$ trajectories on the
normalized-time scale $t\eta/K$; color encodes $\eta$, line style
distinguishes REP (solid) from DReG (dashed), and shading shows
95\% confidence intervals.
Dotted horizontal lines show the exact stationary REP floor
$\eta/(2-\eta/32)$ of the additive-noise linear recursion.}
\label{fig:main-iwae}
\end{figure}

\paragraph{Convergence at exact specification.}
In an exactly specified Gaussian mean family, DReG converges
toward the optimum with a constant step size, while REP
retains a nonzero parameter error
(Figure~\ref{fig:main-iwae}).
The figure shows the central condition $K=32$ with
$\eta\in\{0.025,0.05,0.1\}$ on the common normalized-time
scale $t\eta/K\in[0,3]$.

\begin{figure}[h]
\centering
\includegraphics[width=0.4\textwidth]{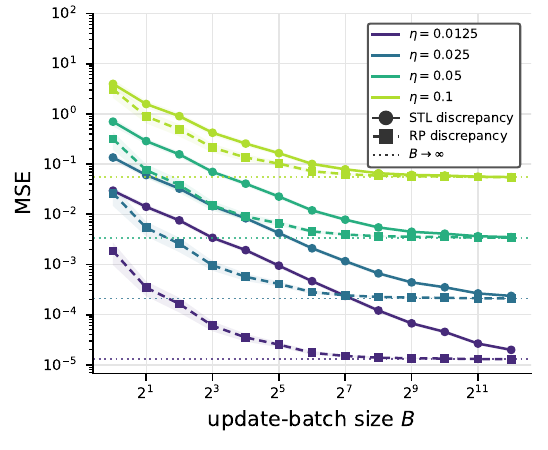}
\caption{Finite-batch and finite-step discrepancies at one fixed
nonlinear variational state. Mean-squared discrepancy
from the divergence-form tangent-kernel particle step as the
update-batch size varies. Bands are 95\% confidence intervals.
Colored dotted lines are the directly computed $B\to\infty$
quantities.}
\label{fig:main-nonlinear-batch-step}
\end{figure}

\paragraph{Finite-batch and finite-step discrepancy.}
At one fixed nonlinear RealNVP state on a banana target, we compare
the particles obtained from an STL parameter step with the
divergence-form tangent-kernel particle Euler step. Let
$\overline h_B^e$ be the KL-gradient estimator from
$e\in\{\stl,\rp\}$, and let $x_i=f_\theta(\eps_i)$ be fixed
evaluation particles independent of the update batch. We measure
\begin{equation*}
D_e(B,\eta)=\frac1M\sum_{i=1}^M\Bigl\|
f_{\theta-\eta\overline h_B^e}(\eps_i)-\bigl[x_i-\eta U_\theta(x_i)\overline h_B^{\rp}\bigr]
\Bigr\|^2.
\end{equation*}
Thus $D_{\rp}$ isolates the nonlinear finite-step remainder, while
$D_{\stl}$ additionally contains the finite-batch estimator
discrepancy.
As the batch size grows, the STL mean-squared discrepancy decreases
approximately as $B^{-1}$ and approaches the RP control, which
contains only the nonlinear finite-step remainder
(Figure~\ref{fig:main-nonlinear-batch-step}). For this RealNVP flow with $p=136$ parameters, the full-RP velocity noise across $256$
particles has numerical rank $9$ and effective rank $1.98$
(Appendix~\ref{app:experiment-details}). The particles
fluctuate along essentially two shared directions. Empirical SVGD
with a universal kernel has no such constraint.

\begin{figure}[t]
\centering
\includegraphics[width=0.8\columnwidth]{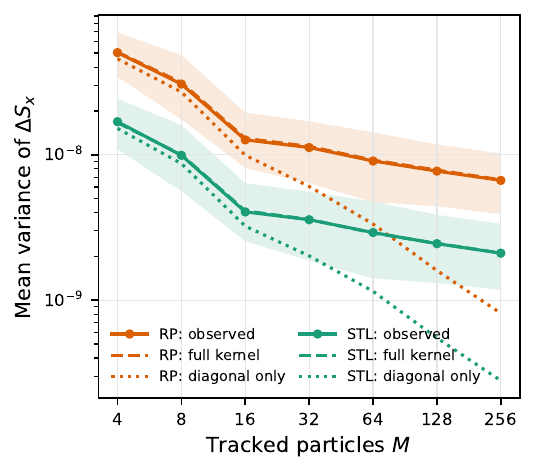}
\caption{Predictive noise in Bayesian logistic regression
($\eta=10^{-3}$, $B=16$). Mean one-step variance of held-out
predictive probabilities versus the number of tracked particles.
Solid lines show observed values, dashed lines the full noise-kernel
prediction, and dotted lines a diagonal approximation that ignores
cross-particle covariance. Shading shows 95\% split-bootstrap
intervals.}
\label{fig:predictive-noise-kernel}
\end{figure}

\paragraph{Nonconjugate posterior.}
On stratified train--test splits of the Breast Cancer Wisconsin
Diagnostic data \citep{breast_cancer_14}, let $\mathbf x_i$ denote a standardized covariate vector
(including an intercept) and $y_i\in\{0,1\}$. We use
\[
\begin{aligned}
\Pr(y_i=1\mid \mathbf x_i,\beta)&=\sigma(\mathbf x_i^\top\beta),\quad \beta\sim\mathcal N(0,100I),\\
q_\theta(\beta)&=\mathcal N(m,LL^\top),
\end{aligned}
\]
where $\sigma(u)=1/(1+e^{-u})$. We test whether the noise kernel
predicts fluctuations of a concrete posterior quantity. At a fixed
reference state, draw and hold fixed latent labels for $M$ tracked
particles $\beta_i=f_\theta(\epsilon_i)$, independently of every
update batch, and define the held-out predictive average
\[
S_{\mathbf x}(\theta)=\frac1M\sum_{i=1}^M\sigma(\mathbf x^\top\beta_i).
\]
For $e\in\{\rp,\stl\}$, let $\mathcal C_\theta^e$ be the
noise kernel of Definition~\ref{def:noise-kernel}, and set
$d_i(\mathbf x)=\nabla_{\beta_i}\sigma(\mathbf x^\top\beta_i)$.
To first order,
\begin{equation*}
\Var(\Delta S_{\mathbf x})
\approx\frac{\eta^2}{BM^2}\sum_{i,j=1}^M
d_i(\mathbf x)^\top\mathcal C_\theta^e(\beta_i,\beta_j)d_j(\mathbf x).
\end{equation*}
We compare this prediction with the observed variance after
exact one-step updates and a diagonal approximation that
omits cross-particle terms ($i\ne j$).

The key intuition is that tracked particles do not fluctuate
independently. Every particle is regenerated from the same updated
parameters, so a single noisy update moves all of them at once. If
the update shifts the mean, every particle shifts with it. Only the
part of the update that reshapes the particle cloud can partially
cancel when particles are averaged. The noise kernel captures this
shared structure through its cross-particle terms, while a diagonal
approximation treats each particle's fluctuation as independent.

The experiment confirms this picture. The full noise-kernel
prediction tracks the observed one-step variance of held-out
predictive probabilities across inputs, estimators, and particle
counts, agreeing to within about $1\%$ with 256 particles
(Figure~\ref{fig:predictive-noise-kernel}). The diagonal
approximation underestimates the same variance roughly eightfold.
The failure is clearest as particles are added. Under independence,
averaging more particles would drive the variance steadily toward
zero, but the observed variance quickly levels off at the floor set
by the shared update (Figure~\ref{fig:predictive-noise-kernel}).
Adding particles reduces the noise in a posterior summary only up to
the point where the shared parameter noise dominates.

\section{Conclusion}\label{sec:discussion}

A variational family fixes the tangent kernel $K_\theta$ that governs where particles drift, while the gradient estimator fixes a finite-rank noise kernel $\mathcal C_\theta^e$ that governs how they fluctuate. Making both kernels explicit yields three practical takeaways:
\begin{enumerate}
    \item \textbf{Near specification, estimator choice dominates.} Score-canceling estimators (STL and DReG) have multiplicative noise and settle at the target, whereas divergence-form estimators (RP and REP) retain transported Fisher noise—causing REP to hit an $\eta/2$ parameter floor that more importance samples $K$ cannot remove.
    \item \textbf{More evaluation particles cannot average away BBVI noise.} Because every particle is regenerated from the same noisy parameter update, fluctuations are correlated across particles via the rank-$\le p$ kernel $\mathcal C_\theta^e$. Ignoring these cross-particle terms underestimates predictive variance roughly eightfold, whereas $\mathcal C_\theta^e$ predicts the exact saturation floor.
    \item \textbf{Choose estimators for the functional of interest.} Even when parameter covariances $\Sigma^{\rp}$ and $\Sigma^{\stl}$ are Loewner-incomparable, projecting $\mathcal C_\theta^e$ onto a target functional's sensitivity ($J_{\mathbf x}$) identifies which estimator yields lower downstream Monte Carlo variance.
\end{enumerate}

\paragraph{Code availability.}
Code, data, and reproduction instructions are available at
\url{https://anonymous.4open.science/r/finite-sample-bbvi-svgd-75E2/}.

\subsection*{AI use statement}

Generative AI tools were primarily used to assist with writing the code for the experiments and for the code to create the figures. During the early phase of this work, we used AI for doing a literature review to identify if this close correspondence between particle flows and variational inference has been reported, which turned out not to be the case and prompted us to look further. AI has also been used in writing parts of the discussion section, the Appendix A where all the experimental details are given and in investigating some of the limitations of our work that we have mentioned. All the text written by AI has been clearly understood, reviewed and refined to make it appropriate for reviewers. We make the code public regardless for transparency and reproducibility. The authors take full responsibility for this work, and the code for it is also made public.

\acknowledgments{%
Funding by the Deutsche Forschungsgemeinschaft (DFG, German Research Foundation) within project 450330162 is gratefully acknowledged.
}

\bibliography{bib}

\section*{Checklist}

\begin{enumerate}

  \item For all models and algorithms presented, check if you include:
  \begin{enumerate}
    \item A clear description of the mathematical setting, assumptions, algorithm, and/or model. [Yes] See Section~\ref{sec:setup} and each result.
    \item An analysis of the properties and complexity (time, space, sample size) of any algorithm. [Yes] Finite-sample behavior is analyzed.
    \item (Optional) Anonymized source code, with specification of all dependencies, including external libraries. [Yes] See the code availability statement.
  \end{enumerate}

  \item For any theoretical claim, check if you include:
  \begin{enumerate}
    \item Statements of the full set of assumptions of all theoretical results. [Yes] They accompany each result.
    \item Complete proofs of all theoretical results. [Yes] See Appendix~\ref{app:proofs} onward.
    \item Clear explanations of any assumptions. [Yes] See Sections~\ref{sec:setup} and~\ref{sec:dreg-convergence} (and Appendix~\ref{app:weak-bias}).
  \end{enumerate}

  \item For all figures and tables that present empirical results, check if you include:
  \begin{enumerate}
    \item The code, data, and instructions needed to reproduce the main experimental results (either in the supplemental material or as a URL). [Yes] The linked repository includes instructions.
    \item All the training details (e.g., data splits, hyperparameters, how they were chosen). [Yes] See Appendix~\ref{app:experiment-details}.
    \item A clear definition of the specific measure or statistics and error bars (e.g., with respect to the random seed after running experiments multiple times). [Yes] Metrics and intervals are defined.
    \item A description of the computing infrastructure used. (e.g., type of GPUs, internal cluster, or cloud provider). [Yes] Experiments run on CPU.
  \end{enumerate}

  \item If you are using existing assets (e.g., code, data, models) or curating/releasing new assets, check if you include:
  \begin{enumerate}
    \item Citations of the creator If your work uses existing assets. [Yes] The dataset creator is cited.
    \item The license information of the assets, if applicable. [Yes] The UCI Breast Cancer Wisconsin (Diagnostic) dataset is distributed under CC~BY~4.0; our reproduction code is provided in the linked repository.
    \item New assets either in the supplemental material or as a URL, if applicable. [Yes] Code and results are linked above.
    \item Information about consent from data providers/curators. [Not Applicable]
    \item Discussion of sensible content if applicable, e.g., personally identifiable information or offensive content. [Not Applicable].
  \end{enumerate}

  \item If you used crowdsourcing or conducted research with human subjects, check if you include:
  \begin{enumerate}
    \item The full text of instructions given to participants and screenshots. [Not Applicable] No human-subject study.
    \item Descriptions of potential participant risks, with links to Institutional Review Board (IRB) approvals if applicable. [Not Applicable] No human-subject study.
    \item The estimated hourly wage paid to participants and the total amount spent on participant compensation. [Not Applicable] No participants.
  \end{enumerate}

\end{enumerate}

\clearpage
\appendix
\crefalias{section}{appendix}
\crefalias{subsection}{appendix}
\thispagestyle{empty}

\onecolumn
\aistatstitle{Finite-Sample Correspondences between Variational Gradient Estimators and Interacting Particle Flows: \\
Supplementary Materials}

\section{Experimental details and additional results}
\label{app:experiment-details}

\subsection{Experimental settings}

We use seed $20260718$ for the exact-specification and
logistic-regression experiments, and seed $0$ for the nonlinear
experiment. The exact-specification experiment follows $2{,}000$
trajectories per condition. For the nonlinear experiment, we draw
$512$ update batches for each combination of batch size $B$ and
step size $\eta$. We approximate its population gradient using
four independent randomized Sobol estimates, each with $65{,}536$
points. The logistic-regression experiment uses five train--test
splits and separate sets of $2{,}048$ updates to estimate the noise
kernel and check its predictions.

\subsection{Constant-step convergence}

We use a Gaussian mean model to isolate the effect of the gradient
estimator. The target is $\pi=\mathcal N(0,1)$, and the variational
family is $q_m=\mathcal N(m,1)$, so only the mean is optimized.
We test $\eta\in\{0.025,0.05,0.1\}$ at $K=32$ (as well as $K\in\{8,128\}$
in the underlying grid).

For each combination, we run $2{,}000$ trajectories: half start at
$m_0=-0.5$ and half at $m_0=0.5$. Every update uses a fresh batch.
Paired REP and DReG trajectories share the same random numbers,
allowing us to compare the estimators under the same draws.
Figure~\ref{fig:main-iwae} shows the mean squared error against
normalized time $t\eta/K\in[0,3]$ for the central $K=32$ condition.

For this family, the DReG update takes the simple form
\[
m_{t+1}^{\dreg}
=
m_t^{\dreg}\left(1-\eta\sum_{i=1}^K\bar w_i^2\right).
\]
Since $\sum_{i=1}^K\bar w_i^2\geq1/K$ and all tested step sizes are
below one, every trajectory satisfies the deterministic reference bound
\[
\left(m_t^{\dreg}\right)^2
\leq 0.25(1-\eta/K)^{2t}.
\]
The dotted horizontal lines in Figure~\ref{fig:main-iwae}
show the REP stationary variance $\eta/(2-\eta/32)$ predicted
by the additive-noise linear model.

\subsection{Finite-batch and finite-step discrepancy}
\label{app:nonlinear-batch-step}

This experiment separates the difference between STL and RP
from the error introduced by taking a finite particle Euler step.
We use a RealNVP with a standard normal base distribution $\mathcal N(0,I_2)$, four coupling layers, hidden width eight with $\tanh$ activations, and $p=136$ parameters, with coupling log-scales bounded via $0.25\tanh(\cdot)$. The target is the two-dimensional banana
density
\[
\log \pi(x)
=
-\frac12\left\{
x_1^2+\left[x_2-0.1(x_1^2-1)\right]^2
\right\}
+\mathrm{const}.
\]
We draw the parameters once at scale $0.5$ with seed $0$, bound
the coupling log-scales by $0.25$, and hold this state fixed
throughout the experiment. We also hold fixed $M=256$ scrambled
Sobol latent points for evaluation, drawn independently of all
update batches.

For each update batch, let $\overline h_B^{\stl}$ and
$\overline h_B^{\rp}$ denote the STL and RP KL-gradient estimators.
Starting from the evaluation particles $x_i=f_\theta(\eps_i)$,
we measure
\[
D_e(B,\eta)
=
\frac1M\sum_{i=1}^M
\left\|
f_{\theta-\eta\overline h_B^e}(\eps_i)
-
\left[x_i-\eta U_\theta(x_i)\overline h_B^{\rp}\right]
\right\|^2,
\qquad e\in\{\stl,\rp\}.
\]
The expression in square brackets is the divergence-form particle
Euler step. Comparing it with the RP parameter step isolates the
nonlinear finite-step error. Comparing it with the STL parameter
step also includes the difference between the two estimators.

We use
\[
B\in\{1,2,4,8,16,32,64,128,256,512,1024,2048,4096\}
\]
and $\eta\in\{0.0125,0.025,0.05,0.1\}$, with $512$ independent
update batches for each pair. Within each replicate, both
parameter steps and the particle step use the same batch.

For $B\leq32$, the fitted log--log slopes of $D_{\stl}$ against
$B$ range from $-0.992$ to $-0.911$. As the batch size increases,
the STL discrepancy approaches the RP control
(Figure~\ref{fig:main-nonlinear-batch-step}).
We approximate the $B\to\infty$ reference using four independent
Sobol estimates with $65{,}536$ points each. The fitted step-size
exponent of the squared population remainder is $4.017$:
halving $\eta$ therefore reduces this error by about a factor
of $16$.

At $B=4096$, the ratio $D_{\stl}/D_{\rp}$ is $1.005$ for
$\eta=0.1$ and $1.540$ for $\eta=0.0125$. The finite-batch
difference remains more visible at the smaller step size,
where the nonlinear remainder is much smaller.

\subsection{Nonconjugate posterior}

We use Bayesian logistic regression to test whether the noise
kernel predicts fluctuations in posterior predictive averages.
We make five stratified 80/20 train--test splits of the Breast
Cancer Wisconsin Diagnostic data. For each split, we standardize
the covariates using the training-set statistics and apply the
same transformation to the test set.

The prior is $\mathcal N(0,100I)$, and the variational family is
the $527$-parameter Gaussian
$q_\theta=\mathcal N(m,LL^\top)$. We optimize the entries of
the lower-triangular matrix $L$ directly, with its diagonal
constrained to be positive. Each fit starts at the Laplace
approximation and uses L-BFGS-B. We evaluate the expected logistic
likelihood by applying a 32-node Gauss--Hermite rule to each
linear predictor. All five fits converge, with final gradient
norms between $1.63\times10^{-5}$ and $1.18\times10^{-4}$.

At each fitted state, we use three independent sets of draws.
The first contains $2{,}048$ batches for estimating the RP and
STL noise kernels. The second contains $2{,}048$ batches for
measuring the actual one-step changes. Both use $B=16$, with
RP and STL sharing draws within each set. The third provides
$256$ fixed latent inputs for the evaluation particles.
Taking the first $M$ inputs gives nested particle sets with
$M\in\{4,8,16,32,64,128,256\}$.

For each validation batch and each step size
$\eta\in\{10^{-4},3\times10^{-4},10^{-3},3\times10^{-3}\}$,
we take one parameter step, regenerate the particles from
their fixed latent inputs, and recompute $S_{\mathbf x}$. Every
repetition starts from the same fitted state, so this
experiment measures one-step variation rather than variation
accumulated during training.

We compute the full covariance prediction through the
parameter covariance. Specifically, let
\[
J_{\mathbf x}
=
\frac1M\sum_{i=1}^M d_i(\mathbf x)^\top U_\theta(\beta_i),
\qquad
\Sigma_B^e=\Cov(\overline h_B^e)=\frac{1}{B}\Sigma^e(\theta).
\]
The predicted variance is then
\[
\eta^2J_{\mathbf x}\Sigma_B^eJ_{\mathbf x}^\top.
\]
This gives the full noise-kernel prediction without constructing
the block covariance matrix for all particles. The diagonal
approximation instead drops the cross-particle terms and sums
the $M$ marginal quadratic forms, divided by $M^2$.
Because $f_\theta(\epsilon)=m+L\epsilon$ is affine, the
parameter step gives an exact linear displacement of each
particle. The only linearization is in passing these
displacements through the sigmoid.

At $M=256$, the observed-to-predicted variance ratio ranges
from $0.991$ to $0.993$ for RP and is $0.995$ for STL at every
tested step size. Figure~\ref{fig:predictive-noise-kernel}
shows the results for $\eta=10^{-3}$, averaged over all
held-out inputs. We form the intervals from $10{,}000$
bootstrap resamples of the five split-level means.
The splits overlap, so these intervals describe variation
across the splits of this dataset; they are not
population-level confidence intervals.

\subsection{Additional diagnostics}

We repeat the batch-size and step-size comparison with an affine
family as a control for
Figure~\ref{fig:main-nonlinear-batch-step}.
The fitted batch-size slope of the STL discrepancy is $-1.003$,
and its dependence on $\eta$ is quadratic up to numerical
precision. The largest RP discrepancy is $3.6\times10^{-32}$,
consistent with the exact identity in
Proposition~\ref{prop:affine}.

\begin{figure}[htbp]
\centering
\includegraphics[width=0.62\textwidth]{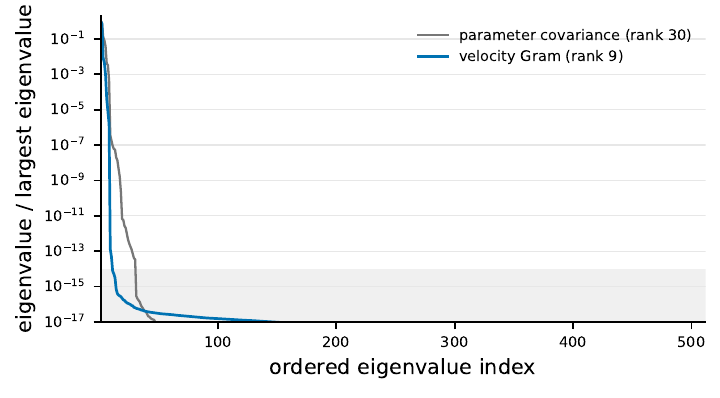}
\caption{Eigenvalue spectra of the parameter and
particle-velocity covariances for the nonlinear RealNVP.
Each spectrum is divided by its own largest eigenvalue.
Shading marks the numerical-zero region.}
\label{fig:app-nonlinear-spectrum}
\end{figure}

We also examine how the RP noise is distributed across directions
at the fixed RealNVP state
(Figure~\ref{fig:app-nonlinear-spectrum}).
We estimate the parameter covariance $\widehat\Sigma$ from
$16{,}384$ independent batches of size $64$. Let
$T\in\mathbb R^{512\times136}$ stack the two-dimensional
tangent maps at the $256$ Sobol evaluation points. The
particle-velocity covariance is
\[
G=T\widehat\Sigma T^\top
\in\mathbb R^{512\times512}.
\]
To compare the shapes of the two spectra, we divide each by
its own largest eigenvalue.

We count numerical rank using the double-precision threshold
$\max\{\text{matrix dimensions}\}
\epsilon_{\rm mach}\lambda_{\max}$
($\epsilon_{\rm mach}\approx2.22\times10^{-16}$), which corresponds to normalized thresholds $136\,\epsilon_{\rm mach}\approx3.02\times10^{-14}$ for $\widehat\Sigma\in\R^{136\times136}$ and $512\,\epsilon_{\rm mach}\approx1.14\times10^{-13}$ for $G\in\R^{512\times512}$.
The resulting ranks are $30$ for $\widehat\Sigma$ and $9$
for $G$, both below the parameter bound $p=136$.
The effective rank of $G$,
$(\tr G)^2/\tr(G^2)=1.98$, indicates that most of the
particle-velocity variance is concentrated in a small
number of directions.

\section{Proofs of the main results}\label{app:proofs}

\subsection{Proof of Lemma~\ref{lem:transport}}
For a smooth compactly supported test function $\varphi$,
\begin{align*}
\partial_{\theta_j}\int \varphi q_\theta\dd x
=\partial_{\theta_j}\E_\omega[\varphi(f_\theta(\eps))]
=\E_\omega[\nabla\varphi(f_\theta(\eps))^\top\partial_{\theta_j}f_\theta(\eps)]
=\int \nabla\varphi^\top u_{\theta,j}\,q_\theta\dd x
=-\int \varphi\,\nabla\!\cdot(q_\theta u_{\theta,j})\dd x,
\end{align*}
which proves the continuity equation weakly. Dividing by $q_\theta$ and expanding the divergence yields the score identity.

\subsection{Proof of Theorem~\ref{thm:correspondence}}
For STL,
\[
-U_\theta(x)h^{\stl}(z)
=-U_\theta(x)U_\theta(z)^\top r_\theta(z)
=K_\theta(x,z)\{\nabla\log\pi(z)-\nabla\log q_\theta(z)\},
\]
which proves the STL identity in Theorem~\ref{thm:correspondence} after averaging. For full reparameterization, Lemma~\ref{lem:transport} gives
$h^{\rp}(z)=-\opdiv U_\theta(z)^\top-U_\theta(z)^\top\nabla\log\pi(z)$, hence
\[
-U_\theta(x)h^{\rp}(z)
=U_\theta(x)\opdiv U_\theta(z)^\top
+K_\theta(x,z)\nabla\log\pi(z).
\]
Since $U_\theta(x)$ is constant in $z$, the $k$th entry of the first term equals $\sum_{l=1}^d\partial_{z_l}[U_\theta(x)U_\theta(z)^\top]_{kl}=[\nabla_z\!\cdot K_\theta(x,z)]_k$. Averaging proves the RP identity in Theorem~\ref{thm:correspondence}.

\subsection{Proof of Theorem~\ref{thm:fisher}}
The factorization in Theorem~\ref{thm:fisher} is immediate from $h^{\rp}-h^{\stl}=s_\theta$. Combining it with Lemma~\ref{lem:transport} gives the empirical Stein residual identity in the same theorem. For evaluation points independent of the update samples,
$\Cov(R_B(x),R_B(x'))=U_\theta(x)\Cov(\overline s_B)U_\theta(x')^\top$
and $\Cov(\overline s_B)=\mathcal I_\theta/B$.

\subsection{Proof of Proposition~\ref{prop:noise-kernel}}
For evaluation points $x_1,\ldots,x_n$ and vectors $c_1,\ldots,c_n\in\R^d$,
\[
\sum_{i,j}c_i^\top\mathcal C_\theta^e(x_i,x_j)c_j
=\Bigl\|(\Sigma^e)^{1/2}\sum_i U_\theta(x_i)^\top c_i\Bigr\|^2\ge0,
\]
so the kernel is positive semidefinite, and the Gram matrix factors through $\Sigma^e\in\R^{p\times p}$, giving the rank bound. The field limit is the multivariate CLT applied to the stacked velocities at the evaluation points.

\subsection{Estimator-dependent weak bias}\label{app:weak-bias}
Let $\theta_B^+=\theta-\eta\overline h_B^e$ and let $\Phi\in C^3(\Theta)$ have bounded third derivatives (or third-order derivatives controlled by a finite-moment envelope of $\overline h_B^e$) and Hessian $H_\Phi$. Under a finite third-moment condition on $\overline h_B^e$,
\begin{equation*}
\E[\Phi(\theta_B^+)\mid\theta]
=\Phi(\theta)-\eta\nabla\Phi^\top g
+\frac{\eta^2}{2}g^\top H_\Phi g
+\frac{\eta^2}{2B}\tr\bigl(H_\Phi\Sigma^e\bigr)
+O(\eta^3).
\end{equation*}
Indeed, a third-order Taylor expansion of $\Phi$ about $\theta$, followed by conditional expectation, uses $\E\overline h_B^e=g$ and $\Cov(\overline h_B^e)=\Sigma^e/B$ to give the displayed expansion. The finite third moment controls the remainder.

\section{Self-interaction and leave-one-out fields}\label{app:self-interaction}

When the evaluation point is one of the update samples, $x=z_b$, Theorem~\ref{thm:fisher} gives
\[
R_{B,b}=-U_\theta(z_b)\Bigl\{\tfrac1B s_\theta(z_b)+\tfrac1B\sum_{b'\ne b}s_\theta(z_{b'})\Bigr\},
\]
so conditioning on $z_b$ yields
\[
\E[R_{B,b}\mid z_b]=-\tfrac1B\,U_\theta(z_b)s_\theta(z_b),
\qquad
\Cov(R_{B,b}\mid z_b)
=\tfrac{B-1}{B^2}\,U_\theta(z_b)\mathcal I_\theta U_\theta(z_b)^\top.
\]
For $B\ge2$, the leave-one-out residual $R_{B,b}^{\mathrm{LOO}}=-(B-1)^{-1}U_\theta(z_b)\sum_{b'\ne b}s_\theta(z_{b'})$ is conditionally unbiased with conditional covariance $(B-1)^{-1}U_\theta(z_b)\mathcal I_\theta U_\theta(z_b)^\top$: the $O(B^{-1})$ bias is removed at the same leading covariance. The identical argument applies to the general noise kernel of Definition~\ref{def:noise-kernel} with $s_\theta$ replaced by the centered estimator error.

\section{Affine families}\label{app:affine}

\subsection{Proof of Proposition~\ref{prop:affine}}
Write
$\overline h_t^{\rp}=(\delta m_t,\delta A_t)$.
Because $f_\theta$ is affine in $\theta$,
\[
f_{\theta_{t+1}}(\eps_i)
=f_{\theta_t}(\eps_i)
-\eta_t(\delta m_t+\delta A_t\eps_i).
\]
If $x_i^{(t)}=f_{\theta_t}(\eps_i)$, then
\[
U_{\theta_t}(x_i^{(t)})\overline h_t^{\rp}
=\delta m_t+\delta A_t\eps_i.
\]
The pathwise identity in
Theorem~\ref{thm:correspondence} therefore identifies the
parameter displacement with the divergence-form particle
displacement computed from the same update batch.
Induction proves the result for as long as the iterates
remain admissible.
No independence assumption on the update labels is needed
for this algebraic identity.

\section{Proofs for the importance-weighted results}\label{app:iw-proofs}

\subsection{Proof of Theorem~\ref{thm:iw-correspondence}}
From the score identity in Lemma~\ref{lem:transport},
\[
U_\theta(x)\{a_\theta(z)-s_\theta(z)\}
=K_\theta(x,z)\nabla_z\log\widetilde\pi(z)+\nabla_z\!\cdot K_\theta(x,z),
\]
since the two terms involving $\nabla_z\log q_\theta$ cancel. Multiplying by $\bar w_i$ and summing proves the REP identity in Theorem~\ref{thm:iw-correspondence}. The identity $U_\theta(x)a_\theta(z)=K_\theta(x,z)\nabla_z\log w_\theta(z)$, multiplied by $\bar w_i^2$ and summed, proves the DReG identity in the same theorem.

\subsection{Proof of Corollary~\ref{cor:iw-target}}
At exact specification, $w_\theta$ is constant, so $a_\theta=0$ and $\bar w_i=1/K$. Substitution into the REP and DReG definitions gives $G_K^{\dreg}=0$ and $G_K^{\rep}=-K^{-1}\sum_i s_i$. Independence of the scores gives $\Cov(G_K^{\rep})=\mathcal I_{\theta_*}/K$, and transporting by $U_{\theta_*}(x)$ proves the covariance claim in Corollary~\ref{cor:iw-target}.

\subsection{Proof of Lemma~\ref{lem:iw-second-moment}}
The pathwise derivative of $W=w_\theta(f_\theta(\eps))$ is $W(a_\theta-s_\theta)$. Since $\E_{q_\theta}[W]=\int\widetilde\pi=\mu$ is $\theta$-independent, differentiation gives $\E[H]=0$. Differentiating the second moment two ways:
\[
\nabla_\theta\E_{q_\theta}[W^2]=2\E[W^2(a_\theta-s_\theta)]
\quad\text{(pathwise)},
\qquad
\nabla_\theta\E_{q_\theta}[W^2]
=\nabla_\theta\!\int\frac{\widetilde\pi^2}{q_\theta}\dd z
=-\E[W^2s_\theta]
\quad\text{(fixed density)}.
\]
Equating yields $\E[W^2s_\theta]=2\E[W^2a_\theta]=2\mu_A$. Finally $\Cov(H,W)=\E[W^2(a_\theta-s_\theta)]=-\mu_A$ using $\E H=0$.

\subsection{Proof of Theorem~\ref{thm:operator-clt}}
The multivariate CLT gives $\sqrt K\,\overline H_K\Rightarrow\mathcal N(0,\E[HH^\top])$ while $\overline W_K\to\mu$ in probability. Slutsky's theorem gives the REP limit once the drift estimate below shows $\sqrt K\,g_K\to0$. For DReG, the delta method for $f(a,w)=a/w^2$ gives the influence expansion
\[
f(\overline A_K,\overline W_K)-f(\mu_A,\mu)
=\frac1K\sum_{i=1}^K\Bigl\{\frac{A_i-\mu_A}{\mu^2}-\frac{2\mu_A(W_i-\mu)}{\mu^3}\Bigr\}
+o_{\mathbb P}(K^{-1/2}),
\]
and the outer $K^{-1}$ in the DReG ratio representation from Section~\ref{sec:clt} yields the $K^{-3/2}$ fluctuation about $\mu_A/(K\mu^2)$. A second-order expansion with the uniform integrability of $\{KR_{2,K}^2\}$ gives $\E[G_K^{\dreg}]=\mu_A/(K\mu^2)+O(K^{-2})$ (and directly expanding $\overline H_K/\overline W_K$ gives $\E[G_K^{\rep}]=-\Cov(H,W)/(K\mu^2)+o(K^{-1})=\mu_A/(K\mu^2)+o(K^{-1})$).
Differentiation under the expectation gives $\E[G_K^{\rep}]=\nabla_\theta\mathcal L_K$, and the identity of \citet{tucker2019dreg} rewrites this same derivative as $\E[G_K^{\dreg}]$, proving exact finite-$K$ equality of the drifts. Hence $g_K=\E[G_K^{\dreg}]=\mu_A/(K\mu^2)+O(K^{-2})$ for both estimators, and centering at $g_K$ does not change either limit. Uniform integrability converts the weak limits into the covariance expansions. The joint statement across evaluation points follows by applying the fixed continuous linear maps $U_\theta(x_j)$ to the parameter-level limits.

\subsection{Proof of Lemma~\ref{lem:iw-curvature}}

Set
$R_\theta(\epsilon)=w_\theta(f_\theta(\epsilon))/\mu$
and $\bar R_\theta=K^{-1}\sum_i R_\theta(\epsilon_i)$.
Then $\E\bar R_\theta=1$ and
$\mathcal L_K=\log\mu+\E\log\bar R_\theta$.
At exact specification, $\bar R_{\theta_*}=1$ and
$\nabla_\theta\bar R_{\theta_*}=-\bar s_K$.
Consequently,
\[
\nabla^2\mathcal L_K(\theta_*)
=\E[\nabla^2\bar R_{\theta_*}]
-\E[\bar s_K\bar s_K^\top]
=-\mathcal I_{\theta_*}/K,
\]
where the first term vanishes by differentiating
$\E\bar R_\theta=1$ twice, and the second follows from
independence and the mean-zero score identity.

For the stationary calculation, consider the additive-noise
linear approximation
\[
e_{t+1}
=
\left(\Id-\frac{\eta}{K}\mathcal I_{\theta_*}\right)e_t
+\eta\xi_t,
\qquad
\E[\xi_t]=0,
\qquad
\Cov(\xi_t)=\frac{\mathcal I_{\theta_*}}{K},
\]
where the innovations $\xi_t$ are independent across iterations
and independent of the current state. Along an eigendirection
of $\mathcal I_{\theta_*}$ with eigenvalue $\lambda>0$,
the contraction coefficient is $1-\eta\lambda/K$.
For $0<\eta\lambda/K<2$, the stationary variance is
\[
v_\lambda
=
\frac{\eta^2\lambda/K}
     {1-(1-\eta\lambda/K)^2}
=
\frac{\eta}{2-\eta\lambda/K}.
\]
If $\eta\lambda_{\max}(\mathcal I_{\theta_*})/K
\le 2-\gamma$ for some fixed $\gamma\in(0,2)$, then
$\eta/2\le v_\lambda\le\eta/\gamma$ on every identifiable
direction. Thus the parameter variance is of order $\eta$
under a uniform stability margin.

The stationary expectation of the quadratic approximation
to the objective gap is
\[
\E\!\left[\frac{1}{2K}e^\top\mathcal I_{\theta_*}e\right]
=
\frac{\eta}{2K}
\sum_{\lambda>0}\frac{\lambda}{2-\eta\lambda/K}
=
\frac{\eta\,\tr(\mathcal I_{\theta_*})}{4K}
+O(K^{-2}),
\]
as $K\to\infty$ with $\eta$ and $\mathcal I_{\theta_*}$ fixed.
These stationary formulas apply to the additive-noise linear
approximation.

\subsection{Proof of Proposition~\ref{prop:dreg-linear}}

\paragraph{Strong growth.}
Since $w_{\theta_*}$ is a.s.\ constant, $\tilde a_{\theta_*}(\eps)=0$ for $\omega$-almost every $\eps$. For $\theta\in N$, convexity of $N$ and Assumption~\ref{ass:local}(ii) give, along the segment from $\theta_*$ to $\theta$,
\[
\|a_\theta(z_i)\|=\|\tilde a_\theta(\eps_i)\|
=\Bigl\|\int_0^1\partial_\theta\tilde a_{\theta_*+t(\theta-\theta_*)}(\eps_i)\,(\theta-\theta_*)\dd t\Bigr\|
\le M(\eps_i)\,\|\theta-\theta_*\|.
\]
Using $\bar w_i\in[0,1]$ with $\sum_i\bar w_i=1$, first $\bar w_i^2\le\bar w_i$ and then Jensen's inequality for the probability weights $\{\bar w_i\}$,
\[
\bigl\|G_K^{\dreg}\bigr\|
\le\sum_{i=1}^K\bar w_i^2\|a_i\|
\le\sum_{i=1}^K\bar w_i\|a_i\|,
\qquad
\bigl\|G_K^{\dreg}\bigr\|^2
\le\sum_{i=1}^K\bar w_i\|a_i\|^2
\le\Bigl(\sum_{i=1}^K M(\eps_i)^2\Bigr)\|\theta-\theta_*\|^2.
\]
Taking expectations and using i.i.d.\ latent draws proves the strong-growth claim in Proposition~\ref{prop:dreg-linear} with $c_K\le K\,\E_\omega[M^2]$.

\paragraph{Stopped local contraction.}
The event $\{\tau>t\}$ is $\mathcal F_t$-measurable, and on it $\theta_t\in N$. Conditional on $\mathcal F_t$, the fresh batch and exact finite-$K$ unbiasedness give $\E[G_K^{\dreg}(\theta_t)\mid\mathcal F_t]=\nabla\mathcal L_K(\theta_t)$, so by Assumption~\ref{ass:local}(i) and the strong-growth bound above,
\[
\E\bigl[\|\theta_{t+1}-\theta_*\|^2\mid\mathcal F_t\bigr]
=\|\theta_t-\theta_*\|^2
+2\eta(\theta_t-\theta_*)^\top\nabla\mathcal L_K(\theta_t)
+\eta^2\,\E\bigl[\|G_K^{\dreg}(\theta_t)\|^2\mid\mathcal F_t\bigr]
\le\rho\,\|\theta_t-\theta_*\|^2
\]
on $\{\tau>t\}$, with $\rho=1-m\eta+c_K\eta^2$. Setting $E_t=\E[\mathbf 1_{\{\tau>t\}}\|\theta_t-\theta_*\|^2]$ and using $\{\tau>t+1\}\subseteq\{\tau>t\}$,
\[
E_{t+1}
\le\E\bigl[\mathbf 1_{\{\tau>t\}}\,\E[\|\theta_{t+1}-\theta_*\|^2\mid\mathcal F_t]\bigr]
\le\rho\,E_t,
\]
and induction from $E_0=\|\theta_0-\theta_*\|^2$ proves the stopped contraction claim in Proposition~\ref{prop:dreg-linear}.

At $\theta_*$, Corollary~\ref{cor:iw-target} gives
$\Cov(G_K^{\rep}(\theta_*))=\mathcal I_{\theta_*}/K$.
Thus REP retains update noise in every identifiable
direction, as used in the linear approximation above.

The bound $c_K\le K\E_\omega[M^2]$ suffices for each
fixed $K$.
A sharper bound follows directly from the proof:
\[
\E\|G_K^{\dreg}(\theta)\|^2
\le
\E\!\left[
\sum_{i=1}^K\bar w_i(\theta)M(\eps_i)^2
\right]\|\theta-\theta_*\|^2.
\]
An $O(1)$ choice of $c_K$ uniform in $K$ would therefore
follow from a bound on the displayed expectation that is
uniform over both $K$ and $\theta\in N$.
We do not impose or establish such a bound here.
Averaging $B$ independent DReG draws replaces $c_K$ by $L^2+c_K/B$ with $L=\sup_N\|\nabla^2\mathcal L_K\|$, and a fixed preconditioner $P\succ0$ rescales $m$ and $c_K$ by its extreme eigenvalues.

\section{Gaussian calculations and variance ordering}\label{app:gaussian-details}

Let $X=m+\sigma\eps$, $\eps\sim\mathcal N(0,1)$, and $\pi=\mathcal N(0,\tau^2)$. For $\theta=(m,\sigma)$ the tangent map at a generated sample is $U_\theta(X)=[1\;\;\eps]$, the tangent kernel is $K_\theta(X,X')=1+\eps\eps'$, and the optimum is $\theta_*=(0,\tau)$. At the optimum the spatial residual vanishes, yet the estimators behave differently sample by sample. Table~\ref{tab:gaussian-target} places the single-sample and importance-weighted estimators in one closed-form comparison. The Price entry follows \citet{kim2026price}, and the IWAE rows use $\widetilde\pi=\pi$ so that Corollary~\ref{cor:iw-target} applies.

\begin{table}[htbp]
\centering
\caption{Estimator noise at the exactly specified Gaussian optimum (before batch factors). REP/DReG rows are the $K$-particle IWAE estimators at the same target.}
\label{tab:gaussian-target}
\small
\begin{tabular}{@{}llll@{}}
\toprule
Estimator & Per-sample contribution & Parameter covariance & Noise kernel $\mathcal C_{\theta_*}(\eps,\eps')$\\
\midrule
STL & $0$ & $0$ & $0$\\[2pt]
Full RP / div.-form SVGD
& $[\eps/\tau,\;(\eps^2-1)/\tau]^\top$
& $\operatorname{diag}(\tau^{-2},2\tau^{-2})$
& $(1+2\eps\eps')/\tau^2$\\[2pt]
Price
& $[\eps/\tau,\;0]^\top$
& $\operatorname{diag}(\tau^{-2},0)$
& $1/\tau^2$\\[2pt]
REP ($K$ particles)
& $-K^{-1}\sum_{i=1}^K s_{\theta_*}(z_i)$
& $K^{-1}\operatorname{diag}(\tau^{-2},2\tau^{-2})$
& $K^{-1}(1+2\eps\eps')/\tau^2$\\[2pt]
DReG ($K$ particles)
& $0$ & $0$ & $0$\\
\bottomrule
\end{tabular}
\end{table}

The table separates a common translation component from a shape component proportional to $\eps\eps'$: full RP carries both, Price only the translation, STL and DReG neither, and REP a $K^{-1}$-attenuated copy of the RP pair. The comparison is local: away from the optimum RP can beat STL, e.g.\ for sufficiently underdispersed initializations. Because $f_{m,\sigma}$ is affine, Proposition~\ref{prop:affine} applies: the RP--STL discrepancy in this family is purely the Fisher residual of Theorem~\ref{thm:fisher}, with no manifold-approximation contribution.

For a general state, define $\beta=m/\tau^2$, $c=\sigma/\tau^2$, $\alpha=c-1/\sigma$. Then $\nabla F(m,\sigma)=[\beta,\alpha]^\top$, $r_\theta(X)=\beta+\alpha\eps$, and
\[
s_\theta(X)=\begin{bmatrix}\eps/\sigma\\(\eps^2-1)/\sigma\end{bmatrix},
\qquad
\mathcal I_{m,\sigma}=\operatorname{diag}(\sigma^{-2},2\sigma^{-2}).
\]
The estimator contributions are
\[
h^{\stl}(X)=\begin{bmatrix}\beta+\alpha\eps\\ \beta\eps+\alpha\eps^2\end{bmatrix},
\qquad
h^{\rp}(X)=\begin{bmatrix}\beta+c\eps\\ \beta\eps+c\eps^2-\sigma^{-1}\end{bmatrix},
\]
with covariances
\[
\Sigma^{\stl}
=\begin{bmatrix}\alpha^2&\alpha\beta\\\alpha\beta&\beta^2+2\alpha^2\end{bmatrix},
\qquad
\Sigma^{\rp}
=\begin{bmatrix}c^2&c\beta\\c\beta&\beta^2+2c^2\end{bmatrix}.
\]
Writing $\delta=(2\sigma^2-\tau^2)/(\sigma^2\tau^2)$,
\[
\Sigma^{\rp}-\Sigma^{\stl}
=\begin{bmatrix}\delta & m/(\sigma\tau^2)\\ m/(\sigma\tau^2) & 2\delta\end{bmatrix}.
\]
Full reparameterization has smaller total variance precisely when $\sigma^2<\tau^2/2$, regardless of $m$. In Loewner order, the difference is definite only when $|m|\le\sqrt2\,|2\sigma^2-\tau^2|/\sigma$, and the covariances are incomparable outside this region. For the quadratic target, a Price estimator is $h^{\price}=[\beta+c\eps,\;\alpha]^\top$ with covariance $\operatorname{diag}(c^2,0)$, yielding the target-point entries of Table~\ref{tab:gaussian-target}. The REP/DReG rows follow from Corollary~\ref{cor:iw-target} with $s$ as above.

\end{document}